\RequirePackage{fix-cm}
\documentclass[10pt]{article}
\usepackage[letterpaper,margin=1in]{geometry}
\usepackage[square,numbers,sort&compress]{natbib}
\usepackage{amsmath,amssymb}
\usepackage{booktabs}
\usepackage{xcolor}
\usepackage{graphicx}
\usepackage{caption}
\usepackage{multicol}
\usepackage{microtype}
\definecolor{citationblue}{HTML}{0064E0}
\usepackage[colorlinks=true,citecolor=citationblue,urlcolor=black,linkcolor=black]{hyperref}

\title{DexTactile-Harness}
\newcommand{\papersubtitle}{Visuotactile In-Context Learning for Dexterous Manipulation}
\newcommand{\equalcontrib}{\texorpdfstring{\hyperlink{equal-contribution}{\textsuperscript{*}}}{}}
\newcommand{\corresponding}{\texorpdfstring{\hyperlink{corresponding-author}{\textsuperscript{\textdagger}}}{}}
\newcommand{\authorsep}{\texorpdfstring{\hspace{0.75em}}{, }}
\author{Shuaijie Li\equalcontrib\authorsep Zezhi Liu\equalcontrib\authorsep
  Jiaxing Yin\authorsep Hanqian Luo\authorsep Deyun Qin\authorsep
  Yupeng Zhou\authorsep Yongchun Fang\corresponding}
\makeatletter
\renewcommand{\maketitle}{%
  {\centering\setlength{\parskip}{0pt}\fontsize{14pt}{16pt}\selectfont\bfseries \@title\par
   \vspace{1pt}\fontsize{13pt}{15pt}\selectfont\papersubtitle\par
   \vspace{4pt}\normalfont\normalsize\@author\par}%
  \vspace{7pt}}
\hypersetup{pdftitle={\@title\space\textemdash\space\papersubtitle},
            pdfauthor={\@author}}
\renewcommand{\section}{\@startsection{section}{1}{\z@}%
  {-2.5ex plus -.5ex minus -.2ex}{1.35ex plus .2ex}%
  {\normalfont\fontsize{14pt}{16pt}\selectfont\bfseries}}
\renewcommand{\subsection}{\@startsection{subsection}{2}{\z@}%
  {-2.1ex plus -.5ex minus -.2ex}{1ex plus .2ex}%
  {\normalfont\large\bfseries}}
\makeatother

\renewenvironment{abstract}
  {\par\linespread{1}\fontsize{10pt}{12pt}\fontseries{b}\selectfont%
   \hyphenpenalty=2000 \noindent\textbf{\textit{\abstractname}}\textemdash\ignorespaces}
  {\par}

\begin{document}
\raggedbottom
\maketitle
\begingroup
  \renewcommand{\thefootnote}{*}
  \footnotetext[1]{\hypertarget{equal-contribution}{}\,These authors contributed equally.\quad
    \hypertarget{corresponding-author}{\textsuperscript{\textdagger}}\,Corresponding author.}
\endgroup

\begingroup
\setlength{\multicolsep}{0pt}
\begin{multicols}{2}
\begin{abstract}
Visual demonstrations show how a robot hand moves, but the fingers often obscure where they touch an object.
Tactile feedback reveals changes in contact, yet their meaning depends on the task stage.
A drop in fingertip force may signal a failing grasp during a lift or a deliberate release after placement.
Can a multimodal agent use visuotactile demonstrations to decide when and how to respond to live tactile feedback?
We introduce \mbox{DexTactile-Harness}, a framework for visuotactile in-context learning with closed-source multimodal agents.
An offline agent analyzes synchronized images, tactile readings, and actions from demonstrations to link contact patterns to task stages.
It encodes these patterns in a task package of instructions, references, and tools.
During execution, the online agent can consult the package to interpret live tactile feedback and plan its next actions.
Under the same standard control-step limit per task, our method achieves 88.5\% success on 78 Bench2Dex episodes, compared with the 25.6\% reported by RoboRSI.
On 220 matched episodes across 11 selected contact-rich DexJoCo2 tasks, we achieve 90.5\% success versus 87.3\% for visual in-context learning.
\end{abstract}

\section{Introduction}

Recent advances in multimodal foundation models have enabled general-purpose agents to operate robots through their sensing and control interfaces~\citep{arxiv_2609_38537,arxiv_2611_01560}.
The boundary between computer use and robot use is becoming increasingly blurred.
In SuperServo~\citep{arxiv_2612_28275}, the computer-use agent \mbox{Skydive} plans robot motions from visual feedback.
Through in-context learning (ICL), robot-use agents (RUAs) can further acquire task-specific knowledge from demonstrations without updating their model~weights~\mbox{\citep{arxiv_2609_34261,arxiv_2610_22471}}.
Dexterous manipulation remains challenging because a multi-fingered hand must coordinate multiple contacts that are often difficult to infer from vision alone~\citep{arxiv_2612_28344,arxiv_2612_23841}.

\hyphenpenalty=500
Fingertip sensors can reveal contacts that are hidden from view. How the robot should respond depends on the current stage of the task~\citep{arxiv_2612_28344}.
Recent work on gripper manipulation shows that multimodal models can use tactile observations to guide their actions~\citep{arxiv_2610_26846,arxiv_2610_27613}.
By analyzing vision and touch together in successful demonstrations, an agent can identify contact patterns to look for as it performs the task~\citep{arxiv_2610_28457}.
For multi-fingered hands, however, the model must interpret how contacts across different fingers evolve together throughout the task~\citep{arxiv_2612_21537}.~\emph{Can~\mbox{closed-source} multimodal agents perform dexterous manipulation more successfully by learning from visuotactile demonstrations and using tactile feedback \mbox{during execution?}}
\end{multicols}
\endgroup

\vspace{6pt}
\noindent
\begin{minipage}{\textwidth}
\captionsetup{type=figure}
\centering
\begingroup
\makeatletter
\let\Gread@transgrouptrue\Gread@transgroupfalse
\makeatother
\includegraphics[width=.88\linewidth]{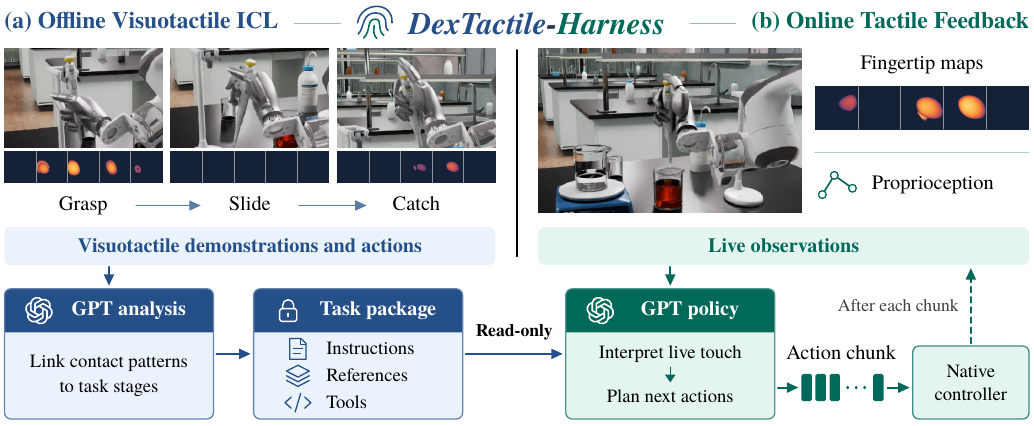}\par
\endgroup
\caption{\textbf{DexTactile-Harness.} (a) The offline agent links contact patterns to task stages. (b) The online agent uses the task package and live feedback to plan each action chunk. Brighter colors indicate greater fingertip deformation.}
\label{fig:harness-overview}
\end{minipage}
\par

\twocolumn
To answer this question, we introduce our framework, \textbf{\mbox{DexTactile-Harness}} (Figure~\ref{fig:harness-overview}). It uses visuotactile ICL to give the policy a reference for interpreting fingertip contact at each stage of a multi-fingered \mbox{manipulation task}.
An offline agent analyzes synchronized images, tactile measurements, and actions from demonstrations. It identifies how contacts change as the hand moves and builds a task package of instructions, demonstration references, and tools.
At each decision, the online agent can compare live fingertip measurements with contact patterns in the package. It uses visual and tactile observations to select the next action chunk. Both stages use each benchmark's native tactile interface without additional training or changes to the \mbox{robot controller}.

We evaluate DexTactile-Harness on Bench2Dex~\citep{arxiv_2609_15726} and DexJoCo2, two dexterous manipulation benchmarks with distinct tactile interfaces and embodiments.
DexTactile-Harness succeeds in 69 of 78 Bench2Dex episodes (88.5\%) across 26 tasks.
For these episodes, RoboRSI~\citep{arxiv_2610_22471} reports 25.6\% success under the same standard control-step limit per task and 61.5\% with up to $10\times$ that limit.
On 11 selected contact-rich tasks from DexJoCo2, our method achieves 90.5\% success (199/220), compared with 87.3\% (192/220) for the visual ICL baseline on the same episodes.

\section{Related Work}
\label{sec:related-work}

\subsection[Robot-Use Agents and GPT-as-Policy]{\raggedright Robot-Use Agents and \mbox{GPT-as-Policy}}
\label{sec:rua}

Language models can make decisions at several levels of robot control.
SayCan~\citep{ichter2023saycan} combines a language model's estimate of how well a skill fits an instruction with a learned estimate of whether the robot can execute that skill.
Code as Policies~\citep{arxiv_2209_07753} lets the model compose perception and control functions into programs that can respond to feedback.
A robot-use agent can also query the model at each decision to obtain numerical actions~\citep{arxiv_2612_17522}.
On RoboDojo, GPT-as-Policy~\citep{arxiv_2609_38537} compares direct generation of end-effector commands with a hybrid strategy. In the latter, GPT reviews a trajectory proposed by $\pi_{0.5}$~\citep{arxiv_2504_16054} and can accept a prefix or supply a short correction.

Direct control of a multi-fingered hand requires the model to coordinate the fingers as they make contact. In simulated dexterous tasks, GPT sometimes pushed the object away by closing several fingers simultaneously~\citep{arxiv_2609_38537}.
Recent dexterous RUA frameworks such as GrimoDex~\citep{arxiv_2612_28344} and PyRUA-Dex~\citep{arxiv_2611_33144} address this challenge by using coding agents to synthesize standalone programmatic policies that execute at test time without language model calls.
In DexTactile-Harness, a closed-source multimodal agent selects actions throughout execution. Between action chunks, it can consult the task package and inspect \mbox{live tactile feedback}.

\subsection{In-Context Learning}
\label{sec:icl}

In-context learning (ICL) allows a language model to infer a task from examples provided at inference time without updating its weights~\citep{brown2020fewshot}.
In robotics, demonstrations can show both how to move and how the environment responds.
Instant Policy~\citep{arxiv_2411_12633} uses a trained graph diffusion model to predict actions from one or two demonstrations and the current point cloud.
RoboICL~\citep{arxiv_2609_34261} represents demonstrations and the agent's own interactions in a common format, linking each action to the observations before and after it.
Self-Shot~\citep{arxiv_2612_20074} builds demonstrations from the agent's earlier attempts and revises them across episodes.

For contact-rich tasks, what the agent learns from a demonstration also depends on which sensor readings accompany the actions.
For gripper manipulation, Yang et~al.~\citep{arxiv_2610_26846} provide vision-based tactile images in both demonstrations and online observations. In Tactile-ETA~\citep{arxiv_2610_27613}, adding tactile observations to demonstrations improved mean success across four simulated gripper tasks with online sensing held fixed.
GPT-as-Tactile-Policy~\citep{arxiv_2610_28457} similarly distills gripper demonstrations into task instructions and representative tactile observations that the model can consult during execution.
These studies focus on grippers. We extend the task packages of RoboRSI~\citep{arxiv_2610_22471} to multi-fingered manipulation. By preserving each benchmark's native tactile format, DexTactile-Harness lets the policy compare live contact patterns across fingers with those in the demonstrations.

\subsection[Contact-Rich Dexterous Manipulation]{\raggedright Contact-Rich Dexterous \mbox{Manipulation}}
\label{sec:contact-rich}

A dexterous hand can reposition an object by changing which fingers support it or by using nearby surfaces for support.
In Dactyl~\citep{arxiv_1808_00177}, a policy trained in simulation learned to move individual fingers to new contact points as it turned an object in a Shadow Hand.
Binary contact sensors and proprioception have also enabled a physical Allegro Hand to rotate objects without vision~\citep{arxiv_2303_10880}.
In EnvDex~\citep{arxiv_2612_23722}, a hand slides a book to the edge of a table or pivots a plate against a wall to make a grasp possible.

How a robot responds to contact depends on when feedback enters the control loop.
CR-Grasp~\citep{arxiv_2612_23841} uses binary contact readings and hand kinematics to refine the wrist pose and finger configuration before regrasping.
TouchWAM~\citep{arxiv_2612_09653} compares measured touch with its prediction during execution and can correct the remaining actions in a chunk while requesting a new plan.
DexMem~\citep{arxiv_2612_21537} studies what a policy can recover from earlier contacts by encoding fingertip forces as sampled readings or intervals of contact.
DexTactile-Harness provides a boundary \mbox{sample} from the benchmark's native tactile sensors between action chunks. The policy can use it to adjust the next movement, but the harness never interrupts an ongoing chunk based on~contact.

\subsection[Improving Model Performance through Harness Design]{\raggedright Improving Model Performance through Harness Design}
\label{sec:harness}

The tools and feedback available to a model can change its performance even when its weights stay fixed.
On SWE-bench Lite, GPT-4 Turbo resolved more issues with SWE-agent's interface for searching, viewing, and editing files than with a shell alone~\citep{arxiv_2405_15793}.
\mbox{SpatialHarness}~\citep{arxiv_2610_12457} gives models access to geometric queries and virtual views of a reconstructed scene. These tools improved mean success under direct control across four real-world manipulation tasks.
Harnesses can also change the actions an agent can request. In $e^2$RUA, revisions that included object-level skills and grasp feedback improved success on held-out tasks for all three models in the harness comparison~\citep{arxiv_2612_10501}.

For contact-rich tasks, the challenge is to distinguish the contribution of model-visible feedback from that of the controller and task guidance.
In Contact Harness, withholding wrist force and torque readings from the model while retaining them for compliant control reduced mean success from 95.0\% to 82.5\% across four simulated tasks~\citep{arxiv_2611_29377}.
Task guidance can also change with the sensing interface. TouchMem~\citep{arxiv_2612_01109}, for instance, adapts its skill library to each tactile representation before evaluation.
DexTactile-Harness keeps the native controller fixed and allows offline tactile preparation and online tactile feedback to be toggled independently.

\section{DexTactile-Harness}
\label{sec:dextactile-harness}

DexTactile-Harness extends the visual ICL framework of RoboRSI~\citep{arxiv_2610_22471} by incorporating tactile information into both demonstration analysis and task execution. The agent can use contact patterns from demonstrations to interpret fingertip measurements at each stage of the task.

Figure~\ref{fig:harness-overview} illustrates the two components of Dex\-Tac\-tile-Harness. \textbf{Offline Visuotactile ICL} (Sec.~\ref{sec:offline-vt-icl}) jointly analyzes visual observations, tactile measurements, and robot actions from demonstrations to construct a task-specific package of instructions, references, and tools.
\textbf{Online Tactile Feedback} (Sec.~\ref{sec:online-tactile}) provides the policy with current fingertip measurements alongside visual and proprioceptive observations.
At each decision step, the policy can consult the prepared package to interpret the current contact state and generate the next action chunk (Sec.~\ref{sec:action-execution}).
Both components operate without updating model weights or modifying the underlying robot controller.

\begin{figure*}[t]
\centering
\includegraphics[width=\linewidth]{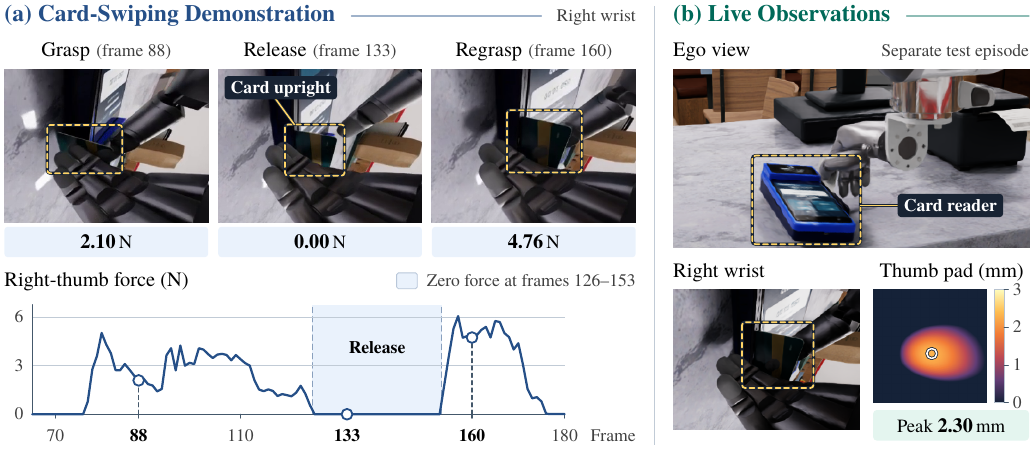}\par
\caption{\textbf{Interpreting contact during card swiping.} (a) The card stays upright in the slot even as right-thumb force falls to zero (shaded interval). Dashed boxes track the card through release and regrasp. (b) Two views and a thumb pad map show one decision in a separate test episode. The ring marks peak deformation.}
\label{fig:card-swiping}
\end{figure*}

\subsection{Offline Visuotactile ICL}
\label{sec:offline-vt-icl}

Following RoboRSI~\citep{arxiv_2610_22471}, we prepare a task-specific ICL package before evaluation.
For each task, the offline agent has access to 100 training demonstrations.
We write demonstration $i$ as
\[
 \tau_i = \{(o^v_{i,t}, s_{i,t}, T_{i,t}, a_{i,t})\}_{t=1}^{L_i}.
\]
Each tuple contains the visual observations, proprioceptive state, native tactile measurements, and commanded action at step $t$ of the $L_i$-step trajectory.
In the visuotactile dataset $\mathcal{D}_{\mathrm{VT}}$, we align visual and tactile observations by demonstration ID and frame index.
We obtain $\mathcal{D}_{\mathrm{V}}$ for the visual baseline by omitting $T_{i,t}$ from each tuple.

Let $K_b$ denote the task package for $b \in \{\mathrm{V},\mathrm{VT}\}$. Given task instruction $g$ and the preparation model $\mathcal{P}_{\theta}$, we obtain
\begin{equation}
 \begin{aligned}
  K_{\mathrm{V}}  &= \mathcal{P}_{\theta}(g,\mathcal{D}_{\mathrm{V}}),\\
  K_{\mathrm{VT}} &= \mathcal{P}_{\theta}(g,\mathcal{D}_{\mathrm{VT}}).
 \end{aligned}
 \label{eq:icl-packages}
\end{equation}

The meaning of a change in fingertip force depends on the stage of manipulation.
In a card-swiping demonstration from DexJoCo2, forces on the right fingertips drop to nearly zero after the hand inserts the card.
The wrist camera still shows the card upright in the slot, and thumb force rises again as the hand regrips it.
\mbox{Figure~\ref{fig:card-swiping}(a)} illustrates how a visual cue can help distinguish a temporary release from a dropped card.

To build $K_{\mathrm{VT}}$, we prompt the offline agent to examine how fingertip contacts evolve as the hand and object move and to identify the demonstration observations that support each tactile cue.
The agent organizes its findings into task-specific guidance, compact demonstration references, and executable tools for analyzing observations and generating actions.
The policy can then compare live fingertip measurements with contact patterns observed at similar stages of the task.

Before evaluation, we verify the demonstration sources, check that the package works without the training data, and make the package read-only.
At test time, the policy cannot access the original demonstrations or \mbox{previous test episodes}.

\begin{table*}[t]
\centering
\caption{Tactile inputs and control settings. $r_k$ denotes the remaining step budget.}
\label{tab:instantiations}
\normalsize
\renewcommand{\arraystretch}{1.06}
\begin{tabular*}{\textwidth}{@{\extracolsep{\fill}}lll@{}}
\toprule
\textbf{Interface} & \textbf{Bench2Dex}~\citep{arxiv_2609_15726} & \textbf{DexJoCo2} \\
\midrule
Fingertip sensing & Grayscale TacMap & Depth map, force, and torque \\
Action targets & Absolute active-joint positions & Wrist pose and 22 joint targets per hand \\
Chunk limit (steps) & $r_k$ & $\min(30,r_k)$ \\
Control rate & 20\,Hz & 30\,Hz \\
\bottomrule
\end{tabular*}
\end{table*}

\subsection{Online Tactile Feedback}
\label{sec:online-tactile}

When online tactile feedback is enabled, DexTactile-Harness provides the policy with fingertip measurements alongside visual and proprioceptive observations.
With the visuotactile ICL package $K_{\mathrm{VT}}$, the policy can interpret these measurements using contact patterns documented for the current stage of manipulation.

At each decision step $k$, the harness collects a single tactile sample $T_k$ across the robot's $S$ fingertip sensors, synchronized with the visual and proprioceptive observations at that step.
Figure~\ref{fig:card-swiping}(b) shows two camera views and the right thumb's deformation map at one such step.
We write the tactile input available to the policy as
\begin{equation}
 z_k = \Phi_{\mathcal{B}}(T_k),
 \label{eq:tactile-views}
\end{equation}
where $\Phi_{\mathcal{B}}$ converts the native measurements of benchmark $\mathcal{B}$ into representations the policy can inspect.
The interface follows the same sensor conventions used during offline preparation.

The policy can inspect spatial contact patterns in tactile images and use Python to compare numerical readings across decisions.
When the benchmark also provides force and torque measurements, the policy can read the raw arrays and a structured text summary for each fingertip.
The harness enables or withholds all available representations together.

The policy receives tactile feedback only at action-chunk boundaries.
It determines how to interpret the measurements and adjust subsequent actions.
The harness provides no privileged object states, contact identities, slip labels, or automatic corrective commands.

\subsection{Action Selection and Execution}
\label{sec:action-execution}

At each decision step, a closed-source multimodal agent combines current observations with the task knowledge prepared offline. It can consult instructions, inspect demonstration references, and invoke tools from the read-only ICL package.

Given the task instruction $g$, the package $K_b$, and the interaction history $h_k$ of the current episode, the policy $\pi$ generates an action chunk
\begin{equation}
 A_k = \pi(g, K_b, h_k, x_k, z_k), \qquad
 A_k \in \mathbb{R}^{n_k \times d_a},
 \label{eq:action-chunk}
\end{equation}
where $x_k$ contains the current visual and proprioceptive observations and any available calibration information, and $z_k$ denotes the tactile feedback defined in Sec.~\ref{sec:online-tactile}. When online tactile feedback is disabled, $z_k = \varnothing$. Each chunk contains $n_k$ consecutive actions of dimension $d_a$. Its length must fit within the remaining $r_k$ control steps and any maximum chunk length $n_{\max}$ set by the benchmark.

The native controller executes the actions in sequence at the benchmark's control frequency. If the episode continues, the policy receives updated observations after the chunk and reassesses task progress. With both $K_{\mathrm{VT}}$ and live touch available, the policy can compare changes in fingertip measurements with demonstrated contact patterns when choosing the next chunk.

The policy closes the loop between action chunks without modifying the native controller. Tactile feedback never triggers automatic corrections or interrupts an ongoing~chunk.

\subsection{Benchmark-Specific Interfaces}
\label{sec:instantiations}

Both benchmarks use $240{\times}240$ fingertip maps (Table~\ref{tab:instantiations}). We use the same sensors in the same order during demonstration analysis and execution.

\noindent\textbf{Bench2Dex.}
The 12 bimanual setups have 8 or 10 fingertips. We stack their TacMaps vertically in one lossless image. The policy can view it alongside RGB images or inspect individual maps in Python. No separate force or torque readings are available.

\noindent\textbf{DexJoCo2.}
We display ten TacMap-LI depth maps in two rows, one for each Sharpa Wave hand. A per-finger table reports force (N), torque (N$\cdot$m), active pixel count, and peak depth (mm). The policy also has access to the raw arrays. Each action specifies targets for both hands~($d_a=58$).

\section{Experiments}
\label{sec:experiments}

\subsection{Experimental Setup}
\label{sec:experimental-setup}

We investigate whether using touch during both demonstration analysis and execution improves dexterous manipulation.
We evaluate bimanual manipulation on Bench2Dex~\citep{arxiv_2609_15726} and conduct paired comparisons on contact-rich tasks from DexJoCo2.

\medskip
\noindent\textbf{Experimental Conditions.}
Table~\ref{tab:online-touch-design} shows the four combinations of offline ICL package and online tactile feedback.
We compare the visual ICL baseline (A) with the full DexTactile-Harness (D) to assess the two components together.
On Bench2Dex, we use the visual baseline results reported by RoboRSI~\citep{arxiv_2610_22471}. On DexJoCo2, we run both conditions on the same tasks and seeds.
We plan to evaluate B and C in the ablation study (Sec.~\ref{sec:touch-comparisons}).

\begin{table}[htbp]
\centering
\renewcommand{\arraystretch}{1.12}
\caption{Experimental conditions for DexTactile-Harness. A check mark indicates access to live touch.}
\label{tab:online-touch-design}
\normalsize
\setlength{\tabcolsep}{1.65pt}
\begin{tabular*}{\columnwidth}{@{\extracolsep{\fill}}llc@{}}
\toprule
Group & Offline ICL & Online Tactile Feedback \\
\midrule
A (Baseline) & Visual & $\times$ \\
B (Planned) & Visuotactile & $\times$ \\
C (Planned) & Visual & \checkmark \\
\textbf{D (Ours)} & \textbf{Visuotactile} & \checkmark \\
\bottomrule
\end{tabular*}
\end{table}

\noindent\textbf{Model Configuration.}
We use two closed-source models. GPT-6-Astra prepares task packages for both benchmarks and acts as the policy on Bench2Dex. On DexJoCo2, we use GPT-6.2-Astra for online execution in both A and D.
We keep model weights fixed and set reasoning effort~to~\texttt{max}.

\medskip
\noindent\textbf{Evaluation Metrics.}
Our primary metric is task success rate (SR), the percentage of evaluated episodes that meet the benchmark's native success criterion.
Appendix~\ref{app:dexjoco2-execution} reports model decisions, control steps, execution time, and failure counts on DexJoCo2.

\subsection{Evaluation on Bench2Dex}
\label{sec:exp-bench2dex}

We evaluate all 26 tasks on Bench2Dex under full randomization.\footnote{The \texttt{inv\_cov} setting varies both scene appearance and geometry, including lighting and object poses. The \texttt{unseen} split uses scene assets held out from the demonstrations.}
For each task, we prepare a visuotactile ICL package from 100 training recordings with synchronized TacMaps and keep it fixed throughout evaluation.
RoboRSI~\citep{arxiv_2610_22471} also uses 100 recordings per task but has no access to touch during preparation or execution.
Both methods use the same episodes and the standard control-step limit for each task.
We also report RoboRSI's results under its extended budget,
which allows extra steps only for episodes that reach the standard limit.

\begin{table}[htbp]
\centering
\renewcommand{\arraystretch}{1.12}
\caption{Bench2Dex results. The middle three rows cover the same 78 episodes. Baseline results are from RoboRSI~\citep[Table~7]{arxiv_2610_22471}. The $\pi_{0.5}$ result covers 50 episodes per task.}
\label{tab:bench2dex-summary}
\normalsize
\setlength{\tabcolsep}{1.3pt}
\begin{tabular*}{\columnwidth}{@{\extracolsep{\fill}}lrrr@{}}
\toprule
Method & \shortstack[r]{Step\\budget} & Successes & SR (\%) \\
\midrule
$\pi_{0.5}$~\citep{arxiv_2504_16054} & $1\times$ & 331/1,300 & 25.5 \\
\midrule
RoboRSI & $1\times$ & 20/78 & 25.6 \\
RoboRSI & $\leq 10\times$ & 48/78 & 61.5 \\
\textbf{DexTactile-Harness} & $\mathbf{1}\times$ & \textbf{69/78} & \textbf{88.5} \\
\midrule
DexTactile-Harness (all) & $1\times$ & 115/130 & 88.5 \\
\bottomrule
\end{tabular*}
\end{table}

\begin{samepage}
At $1\times$, DexTactile-Harness succeeds in 69 of 78 episodes (88.5\%) and RoboRSI in 20 (25.6\%), a gap of 62.8 percentage points (Table~\ref{tab:bench2dex-summary}).
With the extended budget, RoboRSI reaches 48/78 (61.5\%), 26.9 percentage points below our $1\times$ result.
On a larger set of 130 episodes, DexTactile-Harness succeeds in 115 (88.5\%).
\par\end{samepage}

\begin{figure*}[t]
\centering
\includegraphics[width=\linewidth]{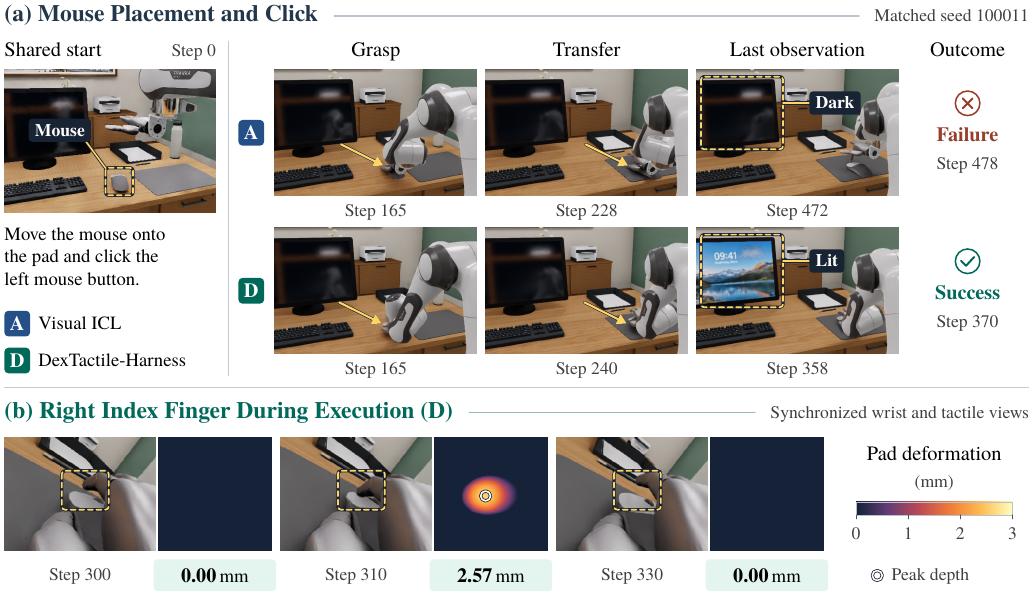}\par
\caption{\textbf{Click Mouse on DexJoCo2.} (a) Rows are aligned by task stage. Arrows point to the hand. The boxed screens show the last observations before scoring. (b) Boxes highlight the right index fingertip in D. The ring marks peak deformation at step 310. Both other samples read zero.}
\label{fig:click-mouse}
\end{figure*}

\subsection{Paired Comparison on DexJoCo2}
\label{sec:exp-dexjoco2}

We compare the visual ICL baseline (A) and Dex\-Tactile-Harness (D) on 11 selected contact-rich tasks from DexJoCo2.
We evaluate both methods on the same 20 seeds per task, yielding 220 matched pairs of valid episodes.
Both methods use the same training demonstrations, control budget, and success criteria.

\begin{table}[!htbp]
\centering
\renewcommand{\arraystretch}{1.25}
\caption{DexJoCo2 success counts for the visual ICL baseline (A) and DexTactile-Harness (D) on the same 20 seeds per task.}
\label{tab:paired-success}
\normalsize
\begin{tabular*}{\columnwidth}{@{\extracolsep{\fill}}lcc@{}}
\toprule
Task & A (Baseline) & D (Ours) \\
\midrule
Assembly           & 19 & 16 \\
Cabinet retrieval  & 18 & 19 \\
Card swiping       & 18 & 18 \\
Childproof bottle  & 18 & 19 \\
Click mouse        & 14 & 18 \\
Fold glasses       & 18 & 18 \\
Hanoi              & 19 & 19 \\
Microwave cook     & 17 & 20 \\
Pipette transfer   & 13 & 15 \\
Power screwdriving & 19 & 17 \\
Water plant        & 19 & 20 \\
\midrule
\textbf{Total} & \textbf{192} & \textbf{199} \\
\bottomrule
\end{tabular*}
\end{table}

\begin{samepage}
On this subset, DexTactile-Harness achieves a success rate of 90.5\% (199/220), compared with 87.3\% (192/220) for the visual baseline, a difference of 3.2 percentage points (Table~\ref{tab:paired-success}).
Our method achieves a higher success rate on six tasks, ties on three, and scores lower on two.
Figure~\ref{fig:click-mouse} shows a matched pair for Click Mouse.
\par\end{samepage}

\subsection{Ablation Studies}
\label{sec:touch-comparisons}

We plan to measure how online tactile feedback changes success rates on matched episodes.
We will vary only access to live touch, comparing C with A using the same visual package and D with B using the same visuotactile package.
We hypothesize that live touch will yield a larger gain with the visuotactile package because it links changes in fingertip contact to specific stages of the task.

\newpage
\section{Conclusion}
\label{sec:conclusion}

With DexTactile-Harness, closed-source multimodal agents can use contact patterns from demonstrations to interpret live tactile feedback.
On the same 78 Bench2Dex episodes, our method achieves 88.5\% success versus 25.6\% for visual ICL under the same standard step limits (Table~\ref{tab:bench2dex-summary}).
On the 11 selected DexJoCo2 tasks, the gap is smaller (90.5\% vs.\ 87.3\%, Table~\ref{tab:paired-success}) and varies across tasks.

These results leave open whether analyzing touch in demonstrations helps the policy use live tactile feedback more effectively.
We will test this by measuring how much online feedback changes task success with visual and visuotactile demonstrations.

\clearpage
\setlength{\bibsep}{1.2pt plus 0.5pt minus 0.5pt}
\renewcommand{\bibfont}{\linespread{1}\normalsize\raggedright\interlinepenalty=10000}

\onecolumn
\appendix
\section{DexJoCo2 Execution Metrics}
\label{app:dexjoco2-execution}

Table~\ref{tab:dexjoco2-execution} compares the visual ICL baseline (A) and DexTactile-Harness (D) on the 220 matched pairs in Sec.~\ref{sec:exp-dexjoco2}.
We measure wall-clock time for each valid episode, excluding offline preparation and queueing.

\begin{table}[htbp]
\centering
\caption{Execution metrics on the 11 selected DexJoCo2 tasks. We evaluated both methods on the same 20 seeds per task.}
\label{tab:dexjoco2-execution}
\renewcommand{\arraystretch}{1.22}
\begin{tabular*}{\linewidth}{@{\extracolsep{\fill}}lrr@{}}
\toprule
Metric & Visual ICL (A) & DexTactile-Harness (D) \\
\midrule
Mean model decisions per episode & 26.0 & 32.8 \\
Mean control steps per episode & 633.0 & 706.2 \\
Mean execution time (min) & 22.2 & 37.1 \\
Median execution time (min) & 14.0 & 18.1 \\
\midrule
Episodes ending in task failure & 19 & 7 \\
Episodes reaching the step limit & 9 & 14 \\
\bottomrule
\end{tabular*}
\end{table}

DexTactile-Harness takes $1.67\times$ as long per episode on average. It incurs fewer task failures but exhausts the control budget more often.

\paragraph{Data attribution.}
The \href{https://huggingface.co/datasets/DexJoCo/DexJoCo2/tree/ddce1280a3611bc68bac28bf08f14cb05e2b0c7c}{DexJoCo2 dataset} (DexJoCo2 contributors, 2026) is available under \href{https://creativecommons.org/licenses/by/4.0/}{CC~BY~4.0}. We used revision \texttt{ddce1280a361}. For display, we cropped and annotated images and colorized fingertip deformation maps.

\paragraph{Use of AI tools.}
The authors used OpenAI's Codex to help draft and edit the manuscript, prepare the figures, and format the paper in \LaTeX.

\end{document}